\documentclass[11pt]{article}
\usepackage[a4paper,margin=27mm]{geometry}
\usepackage[T1]{fontenc}
\usepackage[utf8]{inputenc}
\usepackage{lmodern,microtype}
\usepackage{amsmath,amssymb,amsthm,mathtools}
\usepackage{graphicx,booktabs,caption}
\usepackage[numbers,sort&compress]{natbib}
\usepackage[hidelinks]{hyperref}
\hypersetup{pdftitle={Why Classifiers from Short Keys Work: Predicting Their Error Without Key Search},pdfauthor={Gendo Kumoi}}

\newtheorem{proposition}{Proposition}

\newcommand{\R}{\mathbb{R}}
\newcommand{\E}{\mathbb{E}}

\newcommand{\KL}{\mathrm{KL}}
\newcommand{\tr}{\operatorname{tr}}
\newcommand{\T}{^{\top}}

\title{Why Classifiers from Short Keys Work:\\ Predicting Their Error Without Key Search}
\author{Gendo Kumoi\\ \small Nagaoka University of Technology, Nagaoka, Japan\\ \small \texttt{kumoi@vos.nagaokaut.ac.jp}}
\date{31 December 2026}

\begin{document}
\maketitle

\begin{abstract}
A 57-character string can hold a digit classifier: each character, raised to ten powers in overflowing 64-bit arithmetic, gives the ten weights of one feature, about 0.65 bits per weight. We view choosing such a key as training with the weights restricted to the few that a key can generate, and ask two questions. Can the error rate be known without searching for the key? We predict its mean over random tables of candidates, for the key that minimises a quadratic approximation of the training loss. Keys, predictions and criteria were frozen before the test images were opened. In a single test run on QMNIST digits and Fashion-MNIST, the primary estimate was 0.83 to 1.03 times the measured mean error of the best keys found by annealing in all 18 conditions, mostly too low. A coarser one was closer on average but missed one condition by a factor of 1.42. Why do so few bits suffice? The characters are chosen jointly, so that the errors of coupled columns cancel: choosing the columns separately raises the MNIST error from 7\% to 56\%. Two costs appear when a few columns matter most: all columns share one scale, and bits cannot move between columns. For principal components, moving bits to the important columns at the same key length lowers the MNIST validation error from 38\% to 27\%, and still helps after refinement on the exact loss, which our predictions do not cover. For the original features neither remedy gains much.
\end{abstract}

\section{Introduction}

In December 2026 a post on X showed a complete MNIST classifier in 154 bytes of Python \citep{cranmerpost}. The program computes 57 fixed features of an image and multiplies them by weights that are not stored. They are generated from a 57-character string: the code $u$ of each character is raised to the powers $11,\dots,20$ in 64-bit integers that overflow, and the ten results serve as the weights of that feature for the ten digits. In our rerun the published string classifies 95.11\% of the MNIST test images correctly.

A printable character offers 93 usable values, so each feature receives $\log_2 93\approx 6.5$ bits for ten weights, about 0.65 bits per weight. Most of the powers overflow, so most of the available weights look random, and none of them was designed for digits. This paper asks two questions.
\begin{enumerate}
\item Can the error rate be known in advance, without searching for the string?
\item Why is so little information enough?
\end{enumerate}

We hold the features fixed and study the choice of the key. Every feature has a table of $M$ candidate weight vectors, and a key picks one candidate per feature. Seen this way, nothing about the learning problem is new. The loss is the cross-entropy of logistic regression, as in ordinary training. Only the set of admissible weights has changed, from all of $\R^{57\times10}$ to the $M^{57}$ matrices that a key can generate. In the language of learning theory, this is empirical risk minimisation over a finite class, and the loss caused by the restriction is an approximation error. Overfitting is limited by the size of the class: by Hoeffding's inequality and a union bound over all keys, for a fixed table and features fixed in advance, the training and population error rates of all $93^{57}$ keys differ by at most 5.2 points simultaneously, with probability 0.95 for 50{,}000 images. (This does not cover PCA, which is computed from the training images themselves.)

\begin{figure}[t]
\centering
\includegraphics[width=\linewidth]{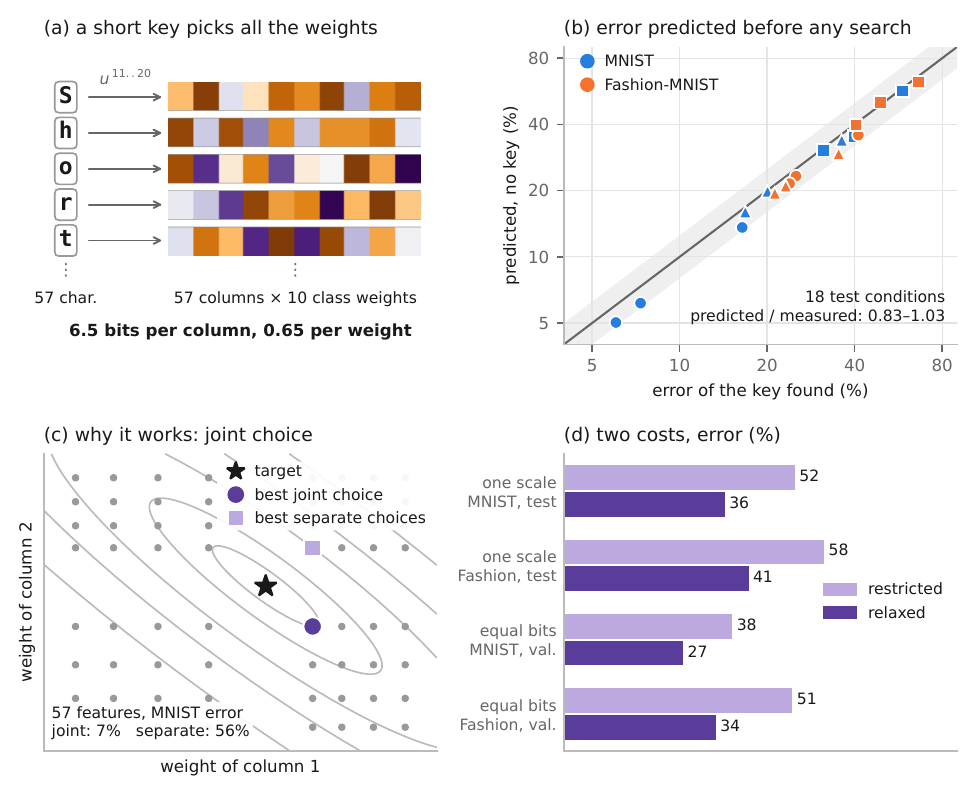}
\caption{Overview. (a)~Each character of the key selects one row of a fixed table of overflowing powers, which gives the ten class weights of one feature (actual values before the class mean is removed; the key is an example). (b)~First claim. Predicted error rates, computed without any key, against the errors of the keys with the smallest distortion found, for the 18 conditions of the single test run. Circles: 57 features, squares: PCA, triangles: rotated PCA. The band marks ratios from 0.8 to 1.25. (c)~Second claim, why short keys work. Two coupled columns with one weight and eight candidates each, solved exactly. Grey dots are the possible pairs and ellipses are levels of the distortion \eqref{eq:D}. The nearest candidate in each column separately (square) makes two errors that add up. The best pair (circle) makes errors that cancel. (d)~Second claim, what costs accuracy when a few columns matter most. All columns share one scale (whitened PCA, test images), and all have the same number of bits (PCA, validation images). Removing either restriction lowers the error. MNIST test images are the additional QMNIST digits throughout (Section~\ref{sec:protocol}).}
\label{fig:setup}
\end{figure}

The question is thus what the restriction costs. To make it tractable we replace the loss by its quadratic approximation around the unrestricted solution, which we call the \emph{teacher}, and call the increase of this approximation the \emph{distortion}. The key that we study is the one with the smallest distortion. Its error rate includes the cost of the restriction and the cost of choosing by the approximation. Since the error depends on the table of candidates, we predict its mean over random tables, and we compare it with the best keys that simulated annealing finds. The published string and strings refined on the exact loss are different keys, and we report them only for reference. Our answer, summarised in Figure~\ref{fig:setup}, is the following.
\begin{quote}
\emph{A short key works because its characters are chosen jointly: when the columns are coupled, the error made in one is cancelled by the others. When a few columns matter much more than the others, two further losses appear: all columns share one scale, and every column has the same number of bits. The error rate of the key with the smallest distortion can be predicted approximately from the training data, before any key is searched.}
\end{quote}
We make two claims, each tested with real keys.
\begin{itemize}
\item \textbf{A prediction of the ten-class error rate that uses no key.} We estimate the smallest distortion that $M$ random candidates per feature allow on average and convert it to an error rate on images (Section~\ref{sec:method}). There are two levels: a coarse estimate that treats the columns as uncoupled at this step, and a finer one that includes the coupling. Both are approximations, not theorems, and neither has a constant fitted to measured keys. The finer one was fixed as the primary prediction before the test. In a single test run it met its criteria, with all 18 conditions inside the interval (Section~\ref{sec:test}). The coarse one is more accurate on average but has one large miss. The finer one is less accurate on average and has none.
\item \textbf{One reason why short keys work, and two costs}, all predicted with the coarse estimate and then confirmed with real keys (Section~\ref{sec:why}). The reason is the joint choice of coupled columns. The costs are the scale that all columns share, which matters when the teacher's weights are concentrated on a few columns, and the equal number of bits per column, which matters when a few weakly coupled columns are much more important than the others.
\end{itemize}
We also report where the approach fails: the primary predictions are biased low, all predictions are less accurate for the error in excess of the teacher, they do not cover keys that are refined on the exact cross-entropy, and they do not apply when the test images follow a different distribution from the training images (Section~\ref{sec:limits}).

\section{Setting}\label{sec:setting}

\paragraph{Features and teacher.} An image is mapped to a feature vector $\phi\in\R^{n}$, $n=57$, and classified into $K=10$ classes by the largest entry of $\phi\T W$ with $W\in\R^{n\times K}$. There is no intercept. The \emph{teacher} $W_0$ is the multinomial logistic regression fitted to the training images with a ridge penalty of $10^{-5}$. We compare three representations:
\begin{itemize}
\item the \emph{57 features} of the original program, which are obtained from second differences and a Fourier transform and are strongly correlated;
\item \emph{PCA}, the first 57 principal components of the pixels after subtracting the mean training image;
\item \emph{rotated PCA}, the same components multiplied by one random orthogonal matrix.
\end{itemize}
Every feature vector is normalised to unit length, which changes no decision. Rotation changes neither the information in the features nor the teacher, since the penalty is invariant as well. It changes only how the information is spread over the features. A fourth representation, \emph{whitened PCA}, divides every component of the normalised PCA vector by its standard deviation (after the normalisation the components are only approximately uncorrelated, so this is not an exact whitening) and is used in Section~\ref{sec:why}. We call a feature together with its weights a \emph{column}, although its weights form a row of $W$.

\paragraph{Tables and keys.} Column $j$ has $M$ candidates $C_j(1),\dots,C_j(M)\in\R^{K}$. A key $x\in\{1,\dots,M\}^{n}$ selects the weights $W(x)$ whose $j$-th row is $C_j(x_j)$. Adding the same number to all classes changes no decision, so we subtract the mean over classes and work with $k=K-1=9$ dimensions per column, in an orthonormal basis. In the original program all columns share one table, $C(i)_e=u_i^{\,e} \bmod 2^{64}$ with the character code $u_i$, read as a signed integer, for $e=11,\dots,20$ (the sign convention is absorbed in the table). Unless stated otherwise we use one table shared by all columns with independent uniform entries. Section~\ref{sec:overflow} returns to the overflowing powers.

\paragraph{Distortion.} Around the teacher, the increase of the mean cross-entropy is approximately
\begin{equation}\label{eq:D}
D(x)=\tfrac12\,(aW(x)-W_0)\T H\,(aW(x)-W_0),
\end{equation}
where the matrices are read as vectors, $H$ is the Hessian of the mean cross-entropy at $W_0$, and the scalar $a>0$ is free because it changes no decision. The key is chosen to minimise $D$ over $x$ and $a$. Because of the ridge penalty, a small first-order term is neglected in this reading. Stated exactly, $D$ is the second-order approximation of the mean Kullback--Leibler divergence from the teacher's class probabilities to those of the key, whose Hessian at $W_0$ is the same $H$. Minimising $D$ is a tractable stand-in for minimising the cross-entropy itself over the same keys. The two agree near the teacher but can differ for a key that remains far from it (Section~\ref{sec:limits}). We write $D_0$ for the value of $D$ at zero weights. The blocks of $H$ between different columns are second moments of the features, weighted by the teacher's class probabilities. We call them the \emph{coupling} of the columns. Strongly correlated features give strong coupling. This coupling is the central object of the paper.

\section{What a key can afford}\label{sec:bounds}

One principle underlies both the predictions and the explanation of the second cost: a key of limited length can steer the weights only so far from random ones, and this holds for every group of columns. We state it for tables that are independent between the columns. The original program and the shared random tables of most experiments are not of this kind, so for them it serves as a model. Section~\ref{sec:overflow} compares shared and independent tables with real keys.

Let the candidates of column $j$ have law $P_j$ on $\R^k$, let $w=(C_1(x_1),\dots,C_n(x_n))$, and let $\ell\ge0$ be any measurable loss that does not depend on the tables. A selection rule may be any measurable, possibly randomised, function of all tables. Let $Q$ be the law of the selected $w$. For a set $A$ of columns, $Q_A$ is the marginal of $Q$ and $P_A=\prod_{j\in A}P_j$.

\begin{proposition}[bit budget]\label{thm:set}
For every selection rule and every non-empty set $A$ of columns, $dQ_A/dP_A\le M^{|A|}$. Hence $\KL(Q_A\|P_A)\le|A|\log M$, and
\begin{equation}\label{eq:V}
\E\,\ell(w)\;\ge\;V:=\inf\bigl\{\E_Q\ell\;:\;\KL(Q_A\|P_A)\le|A|\log M\ \text{ for all } A\bigr\}.
\end{equation}
\end{proposition}

No group of columns can use more than its share of the key: bits cannot be moved to the columns that matter most. The proof is a union bound (Appendix~\ref{app:proofs}). We do not claim the statement as new. For one column it is known from best-of-$M$ sampling \citep{beirami2024}, and for several columns it has the form of the conditions in mutual covering \citep{liu2019}.

The same proof covers shared and overflowing tables if $P_A$ is replaced by the law of the weights that a uniformly random key selects. This extends the statement, not the computation. For a fixed table every single key satisfies the limits, so that $V$ is simply the smallest loss over all keys. For a shared random table the reference law is no longer a product. Our predictions use independent Gaussian candidates and remain an approximation in both cases.

We use \eqref{eq:V} in two ways. Its solution describes the typical weights at a given distortion, which we need to convert a distortion into an error rate (Section~\ref{sec:step2}). And comparing it with the same problem under a limit on the total alone shows what it costs that bits cannot move (Section~\ref{sec:allocate}). For the distortion \eqref{eq:D} with a fixed scale and Gaussian candidates the solution is Gaussian and can be computed for 57 columns, although there are $2^{57}-1$ limits (Appendix~\ref{app:compute}).

As a bound, $V$ is valid but too loose to predict error rates. It is attained when $k$ grows and $H$ acts identically on all $k$ dimensions (Appendix~\ref{app:limit}), but with $k=9$ and $M=93$ it reaches only about three quarters of the true value for uncoupled columns, whatever their number, and in small random problems with three coupled columns and one weight per column about one quarter. The next section therefore uses approximations, to which the guarantee of the bound does not carry over.

\section{Predicting the error rate without a key}\label{sec:method}

The prediction has two parts. One asks how small a distortion the best of the $M^{57}$ keys can reach. The other converts a distortion into an error rate. For the first part we give two estimates, a coarse one and a finer one. Both concern the mean over random tables. The second part is common to both, so we describe it first. \textbf{Everything in this section is an approximation.} No part uses a measured key.

\subsection{From distortion to error rate}\label{sec:step2}

The distortion alone does not determine the error rate, because errors of the same size can point in more or less harmful directions. We need the typical weights at a given distortion. We take them from the constrained problem \eqref{eq:V} with Gaussian candidates $N(0,\tau^2I_k)$, where $\log M$ is replaced by $b\log2$ for a budget of $b$ bits per column and the common size $\tau$ is chosen to minimise the value. The solution is a Gaussian law $Q_b$ over weights with mean distortion $D_b$. We draw 100 weight matrices from $Q_b$, classify 10{,}000 training images with each, and record the average error rate $\mathrm{err}(b)$. This gives a curve from $D_b$ to $\mathrm{err}(b)$, computed on a grid of $b$ for every representation. The number $b$ only moves along the curve. It is not the length of the key. The full matrix $H$, with its coupling, enters the curve.

\subsection{Uncoupled estimate}\label{sec:simple}

The coarse estimate assigns every column the same effective number of bits $b(M)$, namely the number that reproduces the exact answer of the problem without coupling ($H$ proportional to the identity), and predicts $\mathrm{err}(b(M))$. For example $b(93)=4.55$, less than $\log_2 93=6.54$, because the best of finitely many candidates does not reach the rate--distortion limit. For fixed $n=57$ the number depends only on $M$ and $k$, and it hardly changes with $n$ (Appendix~\ref{app:details}). The coupling is not ignored altogether, since it enters the curve. What the estimate ignores is that coupling can also change how well a finite table is used. On the 28 validation conditions where we examined this, the keys always reached a smaller distortion than $b(M)$ bits allow. The estimate therefore tends to be too high, most of all for the 57 features of MNIST at small $M$.

\subsection{Coupled estimate}\label{sec:step1}

The finer estimate takes the tables and the coupling into account. For a given table and scale define
\begin{equation}
Z(\beta)=\sum_{x\in\{1,\dots,M\}^n}e^{-\beta D(x)},\qquad F(\beta)=-\frac{\log Z(\beta)}{\beta}.
\end{equation}
For every $\beta>0$ we have $F(\beta)\le\min_xD(x)$, since $Z(\beta)$ contains the term of the minimiser. Moreover $dF/d\beta=S(\beta)/\beta^2$, where $S\ge0$ is the entropy of the Gibbs distribution, so $F$ increases to $\min_x D$.

The sum has $M^{57}$ terms. We approximate $\log Z$ by expectation propagation \citep{minka}: the sum over the $M$ candidates of one column is carried out exactly, and the influence of all other columns on that column is replaced by a Gaussian. We write $F_{\mathrm{EP}}$ for the resulting approximation of $F$. For uncoupled columns it is exact. Appendix~\ref{app:details} gives the iteration. At low temperature the approximate entropy can become negative, which is impossible for a discrete key. We then regard the system as frozen, as in the random energy model \citep{derrida1981}, and take
\begin{equation}\label{eq:Dhat}
\widehat D=\sup_{\beta>0} F_{\mathrm{EP}}(\beta),
\end{equation}
minimised over the scale $a$. The supremum is attained where the approximate entropy vanishes, if it does. The zero-entropy rule goes back to perceptrons with binary weights \citep{krauth1989} and has a long record in the statistical mechanics of lossy compression \citep{murayama2003,hosaka2002,mimura2009}. When the iteration stops converging before the entropy reaches zero, we extrapolate the entropy linearly in $\log\beta$. The extrapolated part can be large. In the 54 tables behind the 18 test predictions it is at most 2\% of the final value for rotated PCA, but it exceeds 10\% in seven tables of PCA and in five of the 57 features. The extreme case is one table of the 57 features of Fashion-MNIST at $M=256$, where it makes up 0.15 of a final value of $\widehat D/D_0=0.17$. The predictions for these conditions are therefore weaker as calculations than their agreement with the measurements suggests. Other rules of extrapolation change the predictions by at most 2.2 points (Appendix~\ref{app:details}). We average $\widehat D$ over three tables drawn afresh and never used for a search (six for the overflow tables of Section~\ref{sec:overflow}) and read the predicted error rate off the curve of Section~\ref{sec:step2} at $\widehat D$.

As a check, on problems with 6 columns, 8 candidates and $k=3$, where all keys can be enumerated, the mean of the estimate divided by the exact mean was 1.000, 0.989 and 0.967 for no, moderate and strong coupling. For a single table the root mean square deviation was 0.03\%, 2.1\% and 7.3\% of the mean.

The coupled estimate was developed after the uncoupled one, because of the misses of the latter on validation images. We fixed it as the primary prediction before the test and report both throughout.

\section{Experiments}

\subsection{Protocol}\label{sec:protocol}

\paragraph{Data.} We use MNIST \citep{mnist}, Fashion-MNIST \citep{fashionmnist} and KMNIST \citep{kmnist}. The 60{,}000 training images of each are split into 50{,}000 for fitting the teacher, choosing keys and computing predictions, and 10{,}000 for validation. The theory was developed with the validation images of MNIST and Fashion-MNIST. KMNIST entered only afterwards. Its validation images took part in no design decision, and its predictions were fixed before any key was measured.

\paragraph{Key search.} For every table we run simulated annealing on \eqref{eq:D} 12 times (six starting points, two temperature schedules) with 5{,}000 sweeps each and keep the key with the smallest $D$. Annealing on a quadratic approximation around a teacher is not our invention. A public program found strings for this classifier in the same way \citep{mnist154}. The search is not guaranteed to find the smallest $D$. Unless stated otherwise, ``key'' below means the key selected in this way, and not the key with the smallest cross-entropy or error.

\paragraph{Test.} Before opening any test file we committed the keys, the predictions, the scoring program and the pass criteria to a repository and tagged that state. The test was then run once. For MNIST we use the 50{,}000 additional QMNIST test digits \citep{qmnist} as the primary test set, because the usual 10{,}000 test images had been used repeatedly by others in the exploration that inspired this work. For Fashion-MNIST we use its 10{,}000 test images. Every number is an average over 24 tables that had not been used before, given with its standard error over tables. The primary criterion was that at least 16 of 18 ratios of predicted to measured error lie in $[0.8,1.25]$, with a rank correlation of at least 0.95.

\subsection{Development results in brief}

On the validation images of MNIST and Fashion-MNIST, the coupled estimates were within a factor of 0.82 to 1.05 of the measured error on 34 conditions. For six of them, those with $M=24$, the prediction was fixed before the measurement. The other 28 had already been measured when we computed the predictions, so they are a consistency check. On KMNIST, the nine predictions were within 0.94 to 0.99 (Figure~\ref{fig:curves}, right). The uncoupled estimate was within the interval $[0.8,1.25]$ in 21 of the 24 conditions of the three representations with $M\in\{16,24,32,256\}$, with ratios from 0.98 to 1.60.

\subsection{Test results}\label{sec:test}

\begin{figure}[t]
\centering
\includegraphics[width=\linewidth]{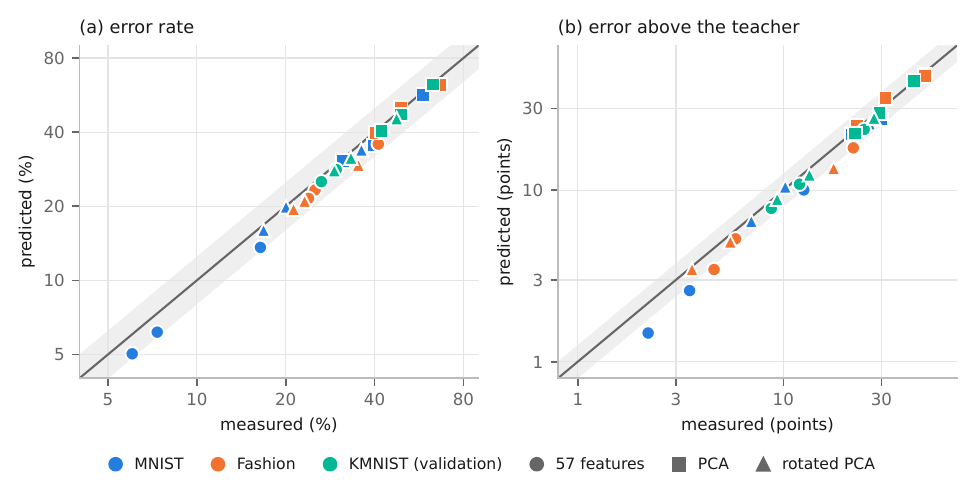}
\caption{Predicted and measured error rates. MNIST and Fashion-MNIST: single test run. KMNIST: validation images, which had no part in developing the theory. The band marks ratios from 0.8 to 1.25. (a) Error rate. (b) The same after subtracting the error rate of the teacher, on the training images used by the curve for the prediction and on the test (KMNIST: validation) images for the measurement. Predictions are coupled estimates.}
\label{fig:scatter}
\end{figure}

\begin{table}[t]
\centering\small\setlength{\tabcolsep}{5pt}
\caption{Single test run. Error rates in percent, with the teacher's error in parentheses. ``Excess'' is the ratio of predicted to measured error after subtracting the teacher's error on the same images from each. It was computed after the test.}
\label{tab:test}
\begin{tabular}{@{}lrrrrrrr@{}}
\toprule
& & & \multicolumn{3}{c}{coupled estimate (primary)} & \multicolumn{2}{c}{uncoupled estimate}\\
\cmidrule(lr){4-6}\cmidrule(l){7-8}
condition (teacher) & $M$ & measured & value & ratio & excess & value & ratio\\
\midrule
MNIST, 57 features (3.8) & 16 & 16.4 $\pm$ 0.60 & 13.6 & 0.83 & 0.80 & 23.4 & 1.42 \\
 & 93 & 7.3 $\pm$ 0.09 & 6.2 & 0.84 & 0.74 & 8.2 & 1.11 \\
 & 256 & 6.0 $\pm$ 0.04 & 5.0 & 0.83 & 0.67 & 6.2 & 1.02 \\
\addlinespace[2pt]
MNIST, PCA (9.8) & 16 & 58.5 $\pm$ 0.90 & 56.7 & 0.97 & 0.97 & 58.8 & 1.00 \\
 & 93 & 39.8 $\pm$ 0.69 & 35.4 & 0.89 & 0.87 & 40.1 & 1.01 \\
 & 256 & 31.3 $\pm$ 0.54 & 30.5 & 0.98 & 0.99 & 32.0 & 1.02 \\
\addlinespace[2pt]
MNIST, rotated PCA (9.8) & 16 & 36.1 $\pm$ 0.58 & 33.9 & 0.94 & 0.93 & 37.1 & 1.03 \\
 & 93 & 20.1 $\pm$ 0.14 & 19.9 & 0.99 & 1.03 & 22.5 & 1.12 \\
 & 256 & 16.8 $\pm$ 0.10 & 16.0 & 0.95 & 0.94 & 18.3 & 1.08 \\
\addlinespace[2pt]
Fashion, 57 features (19.3) & 16 & 41.2 $\pm$ 1.84 & 35.8 & 0.87 & 0.81 & 42.7 & 1.04 \\
 & 93 & 25.1 $\pm$ 0.21 & 23.3 & 0.93 & 0.89 & 25.6 & 1.02 \\
 & 256 & 23.9 $\pm$ 0.27 & 21.5 & 0.90 & 0.75 & 22.9 & 0.96 \\
\addlinespace[2pt]
Fashion, PCA (17.7) & 16 & 66.6 $\pm$ 1.28 & 62.4 & 0.94 & 0.95 & 65.6 & 0.99 \\
 & 93 & 49.0 $\pm$ 1.60 & 50.5 & 1.03 & 1.10 & 49.1 & 1.00 \\
 & 256 & 40.4 $\pm$ 1.59 & 39.8 & 0.98 & 1.05 & 41.0 & 1.01 \\
\addlinespace[2pt]
Fashion, rotated PCA (17.7) & 16 & 35.2 $\pm$ 0.73 & 29.4 & 0.84 & 0.77 & 35.4 & 1.01 \\
 & 93 & 23.2 $\pm$ 0.10 & 21.0 & 0.91 & 0.91 & 23.3 & 1.01 \\
 & 256 & 21.3 $\pm$ 0.09 & 19.4 & 0.91 & 0.96 & 20.9 & 0.98 \\
\bottomrule

\end{tabular}
\end{table}

\begin{figure}[t]
\centering
\includegraphics[width=\linewidth]{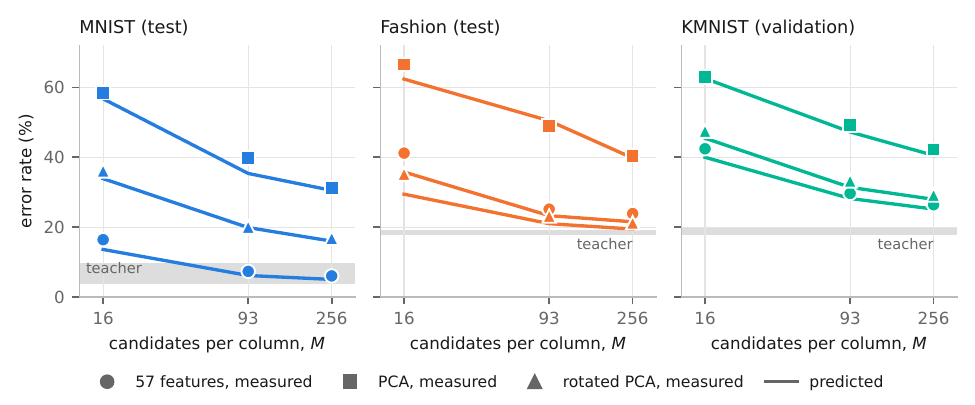}
\caption{Error rate against the number of candidates per column. Markers: measured, with standard errors. Lines connect the coupled estimates at $M=16$, 93 and 256. Grey: range of the teacher's error over the three representations.}
\label{fig:curves}
\end{figure}

Table~\ref{tab:test} and Figures~\ref{fig:scatter} and~\ref{fig:curves} show the result. All 18 ratios lie between 0.83 and 1.03, and the rank correlation is 0.994, so the primary criterion is met. The 18 conditions are six combinations of data and features with three values of $M$ each, not 18 independent successes. Four observations qualify this success.

\emph{The coupled estimates are biased low.} The measured error is higher than predicted in 17 of 18 conditions.

\emph{The error above the teacher is predicted less well.} When a key is nearly as good as its teacher, the teacher's error dominates both numbers and helps the ratio. We therefore also compare the excess over the teacher. The prediction counts errors on training images, so we subtract the teacher's error on those images from the prediction and its error on the test images from the measurement. The ratios then range from 0.67 to 1.10, and 13 of 18 lie in $[0.8,1.25]$ (a fourteenth is 0.799, shown as 0.80 in the table). The worst case is that of the 57 features of MNIST at $M=256$ (Figure~\ref{fig:scatter}b). This comparison was not among the criteria, and we made it after the test. Our first version subtracted the teacher's test error from both sides, which mixes two sets of images. It gave 0.49 to 1.04, with 9 of 18 in the interval.

\emph{The uncoupled estimate is more accurate on average, the coupled one has no large miss.} Table~\ref{tab:summary} compares the two. The mean absolute relative deviation is 5.4\% for the uncoupled estimate and 8.6\% for the coupled one, and the uncoupled one is closer in 14 of 18 conditions, with one virtual tie. It fails for the 57 features of MNIST at $M=16$, where its prediction is 1.42 times the measured error and the coupled estimate gives 0.83. Including the coupling thus does not improve the accuracy across the board. What it adds is protection against large misses, which occur for strongly coupled columns and small $M$. For a quick answer we would use the uncoupled estimate, and add the coupled one when the features are strongly coupled or $M$ is small. The coupled estimate remains the primary one here because we had fixed it before the test. The two estimates mostly err in opposite directions, but we have no proof that they bracket the error.

\begin{table}[t]
\centering\small
\caption{The two estimates over the 18 conditions of Table~\ref{tab:test}. Deviations are those of the predicted from the measured mean error rate. Except for the first and the sixth row these measures were chosen after the test.}
\label{tab:summary}
\begin{tabular}{@{}lrr@{}}
\toprule
& coupled (primary) & uncoupled\\
\midrule
ratio in $[0.8,1.25]$ & 18 of 18 & 17 of 18 \\
mean absolute relative deviation & 8.6\% & 5.4\% \\
mean absolute deviation & 2.3 points & 1.1 points \\
largest absolute relative deviation & 17\% & 42\% \\
mean signed deviation & $-$2.1 points & $+$0.8 points \\
rank correlation & 0.994 & 0.965 \\
closer to the measurement & 4 of 18 & 14 of 18 \\
\bottomrule

\end{tabular}
\end{table}

\emph{The predictions concern the mean over tables.} Single tables differ from this mean. The standard deviation between tables lies between 0.2 and 2.9 points for the 57 features of MNIST, but reaches 7.8 points for the PCA and 9.0 points for the 57 features of Fashion-MNIST. We did not test whether the error of a single table can be predicted.

\paragraph{Actual strings.} The strings of the original program are not covered by the predictions. For reference we selected one 57-character string per data set from the 93 printable characters, by lowest training cross-entropy among eight searches that were refined on the exact cross-entropy. The MNIST string has an error of 6.5\% on the QMNIST digits and 6.2\% on the usual test images. The Fashion-MNIST string has an error of 23.9\%. The published string is better on MNIST (4.9\% on the usual test images). We do not know how it was found.

\subsection{Overflowing powers}\label{sec:overflow}

The original program uses powers that overflow, not random numbers. The map from characters to weights is deterministic, and it has visible structure: if the code $u$ is divisible by $2^s$, then $u^e$ vanishes modulo $2^{64}$ as soon as $se\ge64$. Multiples of 64 therefore give zero weights for all ten classes.

We nevertheless find that overflow tables behave much like random ones. On validation images, with 200 tables of each of four kinds (overflowing powers, one uniform table shared by all columns, independent uniform tables, and independent Gaussian tables), the mean error rates at $M=93$ span 6.84--6.95\% for the 57 features of MNIST, 24.6--24.8\% for those of Fashion-MNIST, and 49.1--50.2\% for the PCA of Fashion-MNIST. Two of the four kinds are independent between the columns, as Proposition~\ref{thm:set} assumes. That the shared tables give nearly the same error rates supports the use of the independent case as a model for them. The coupled estimate accepts any table, so we applied it to overflow tables of 93 consecutive integers. In the test run the ratio of predicted to measured error for the 57 features was 0.84 on MNIST (measured 7.2\%) and 0.91 on Fashion-MNIST (25.5\%), within the pre-specified interval. This is empirical evidence, not a proof that overflowing powers are as good as random numbers. There is one exception. When the keys for the PCA of Fashion-MNIST were refined on the exact loss (Section~\ref{sec:limits}), overflow tables were worse than random ones by 1.5 points (95\% interval 0.4 to 2.7, 50 tables of each kind, computed afterwards).

These overflow tables use integers from 200 upwards. The 93 printable characters are smaller numbers. Of their 930 powers, 26 do not overflow and 41 vanish. We tested this table only through the actual strings of Section~\ref{sec:test}.

\subsection{Known formulas}\label{sec:baselines}

Existing high-rate analyses of quantisation with a Hessian express the loss through the Cholesky factor of the second-moment matrix of the features \citep{li2026,watersic}. They do not give error rates, and their authors do not claim validity at our low, fixed number of bits. We used six such scores, each with two column orders, as baselines. Three are taken from these formulas, and three are our adaptations to a fixed number of bits per column or to the matrix $H$.

They order conditions well when mainly $M$ varies. On 30 validation conditions (three representations, five values of $M$, two data sets), three of our adapted versions reach a rank correlation of at least 0.97 on both data sets, similar to our prediction. A second set has 18 conditions at $M=93$: nine representations, among them whitened PCA with and without rotation, on two data sets. To compare values, we gave each score an advantage, a log-linear calibration to the 18 measured errors of the second set. The best one then places 14 of the 24 conditions of the first set with $M\ne93$ within a factor of 0.8 to 1.25. Without using a measurement, the coupled estimate places all 24 and the uncoupled estimate 21. For the order within the second set, no score reaches our criterion of a rank correlation of 0.95 on both data sets, whereas the uncoupled estimate, the only one we had at that time, reaches 0.97. The advantage of our estimates is therefore in the values, and in conditions where the shared scale matters.

\section{What makes short keys work, and what costs them}\label{sec:why}

\begin{figure}[t]
\centering
\includegraphics[width=\linewidth]{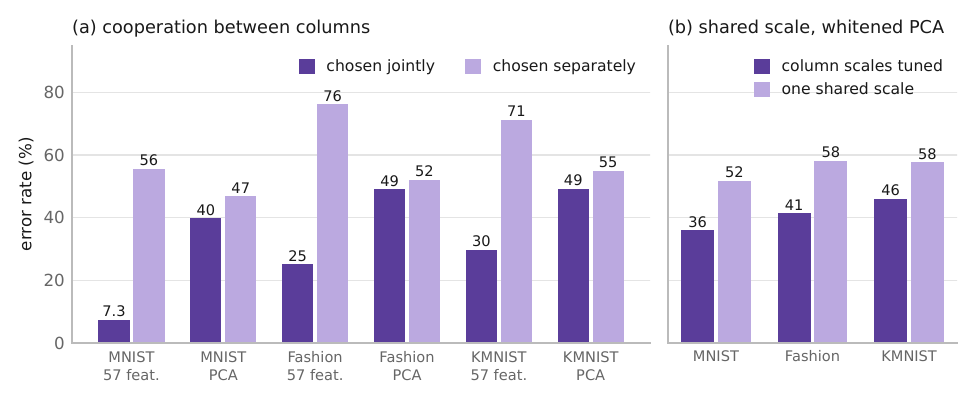}
\caption{Measured error rates at $M=93$. (a) Keys chosen jointly, and keys for which every column takes the candidate that is best for it alone. (b) Whitened PCA with the scale shared by all columns, and after multiplying every column by a constant computed without any key. MNIST and Fashion-MNIST: test. KMNIST: validation.}
\label{fig:reasons}
\end{figure}

The uncoupled estimate is simple enough to be repeated with one ingredient changed. This isolates one effect that makes short keys work and two that cost accuracy, and all can be tested with real keys (Figure~\ref{fig:reasons} and Table~\ref{tab:allocate}). All predictions in this section are uncoupled estimates unless stated otherwise.

\subsection{Why they work: the joint choice}

One column has 6.5 bits for nine free weights and approximates the teacher poorly. When the columns are coupled, however, an error in one column can be compensated by another. To measure this effect we let every column choose its best candidate while ignoring the coupling, that is, using only its own $9\times9$ block of $H$. The common scale is chosen by the same rule, as the best one for the sum over the separate columns.

For the 57 features, separate choice is disastrous. In the test run the error rises from 7.3\% to 55.6\% on MNIST and from 25.1\% to 76.2\% on Fashion-MNIST. For PCA, whose columns are nearly uncoupled, it rises by only 7.0 and 3.0 percentage points. The pre-specified criteria (at least 22 points for the 57 features and less than 10 for PCA) are met. On validation images we had predicted these error rates for ten conditions by deleting the coupling from the choice. The ratios were 0.96 to 1.09.

This does not say that correlation is good in itself. Ignoring the coupling hurts more when there is more of it, and separate choice is an extreme comparison. Sequential schemes that correct later columns for earlier errors, such as GPTQ \citep{gptq}, capture part of the effect, and we did not test them. What the experiment shows is that the low error of the short keys depends on the joint choice. It does not show that coupled columns need fewer bits. A stronger statement of that kind, that the keys come closer to the limit of $\log_2M$ bits per column when cooperation matters more, failed our own test on validation images: over ten conditions the rank correlation was 0.24, against a criterion of 0.7.

\subsection{First cost: one scale for all columns}

The candidates of all columns share one scale $a$. If the teacher's weights are concentrated on a few columns, the candidates are too small for the heavy columns and too large for the light ones. This happens in whitened PCA: for MNIST the teacher's weights there are spread over an effective number of about 10 of the 57 columns, against 40 after a random rotation. (With $\omega_j$ the squared size of the weights of column $j$, this number is $(\sum_j\omega_j)^2/\sum_j\omega_j^2$.)

The Gaussian solution behind the curve of Section~\ref{sec:step2} also yields the best size $\tau_j$ of the candidates for every column. Multiplying feature $j$ by $\tau_j$, with the teacher adjusted so that its decisions do not change, removes the mismatch without looking at any key. In the test run this lowers the error of whitened PCA from 51.7\% to 36.0\% on MNIST and from 58.3\% to 41.3\% on Fashion-MNIST, well above the pre-specified 6 points. On KMNIST validation images it falls from 57.7\% to 46.0\%, where the coupled estimate had predicted 55.6\% and 45.3\%.

Whitened PCA was chosen to show the effect, and there it is large. For the other representations it is smaller. On validation images at $M=93$, tuning lowers the error of the 57 features from 7.1\% to 6.1\% on MNIST and from 25.3\% to 24.5\% on Fashion-MNIST, where the difference is not clear against the standard errors. For PCA it falls from 37.7\% to 35.7\% and from 51.2\% to 45.1\%. The shared scale is therefore not the main limit for the 57 features. Tuning does not remove most of the loss of whitened PCA either: its teacher has an error of about 10\% on MNIST and 17\% on Fashion-MNIST. What remains includes the limited number of bits and the second cost, to which we now turn.

It is known that a random rotation can improve quantisation \citep{quip,quipsharp,li2026,turboquant}. On validation images rotation improved whitened PCA by 13.7 (MNIST) and 15.2 points (Fashion-MNIST), averaged over two rotations. After tuning the column scales, the remaining gain, for one rotation, was 0.0 and 1.4 points. In this setting the benefit of rotating whitened PCA is thus almost entirely a repair of the scale mismatch. The coupled estimate reproduces the vanishing gain on MNIST but failed our criterion on Fashion-MNIST, where it still predicts a gain of 5.2 points (the criterion was less than 4.9). The column constants must be stored or generated too, and we did not count their cost.

\subsection{Second cost: bits cannot move between columns}\label{sec:allocate}

Every character carries the same number of bits, whether its column matters or not. Proposition~\ref{thm:set} states this as one limit for every set of columns. To see what the limits on proper subsets cost, we solve \eqref{eq:V} with $b=4.55$ bits per column and compare it with the same problem under the limit on the total alone. For Gaussian candidates the latter value does not change when the features are rotated, because the law of the candidates is the same in all directions. For PCA and rotated PCA it corresponds to the same error rate, about 22\% on MNIST and 23--24\% on Fashion-MNIST. With all limits, the estimate for rotated PCA stays within 0.4 points of these values, while that for PCA rises to 40\% and 49\%. In this calculation, PCA is therefore worse than its rotation (Table~\ref{tab:test}) not because the key is too short, but because bits cannot be moved to the few columns that matter most. The same holds for whitened PCA with tuned scales, where the estimate would fall from 38\% to 19\% on MNIST and from 42\% to 23\% on Fashion-MNIST if only the total were limited. For the 57 features the limits on subsets cost at most 0.5 points, although the importance of their columns is just as uneven. (As importance of column $j$ we take the distortion caused by setting its teacher weights to zero. The ten most important columns hold 68\% of the total for the 57 features and 71\% for PCA on MNIST.) The two values agree exactly when the solution under the limit on the total, if it is unique, respects the limits of all subsets, which can be checked without any key. The 57 features come close to this case. We attribute it to their coupling, through which other columns can make up for what an important column lacks. The share of bits spent on the dependence between columns does not decide this alone. It is 46\% for the 57 features on both data sets, but it is larger for PCA (26\% and 37\%), which suffers, than for rotated PCA (20\% and 30\%), whose importance is spread more evenly and which does not.

This explanation was found after the error rates of PCA and rotated PCA were known, so we tested it with a new prediction. Column $j$ now chooses among $2^{m_j}$ candidates with $1\le m_j\le10$ and $\sum_jm_j=372$, slightly less than the $57\log_293=372.7$ bits of the original key. The $m_j$ are computed from the training images without any key, by moving bits to the columns where the estimated distortion falls most. As a control we assign the same $m_j$ to the columns in random order. The predictions and four criteria were fixed before the measurement on validation images (Appendix~\ref{app:details}), and all four were met. Table~\ref{tab:allocate} shows that the chosen allocation lowers the error of PCA by 11.0 points on MNIST and 17.2 points on Fashion-MNIST, and changes that of the 57 features by at most 1.9 points. All eight predictions are within a factor of 0.99 to 1.14 of the measurements. With at most 1024 candidates, a limit that 19 of the PCA columns reach, PCA does not come down to the value for the total alone, and rotation remains the better remedy. The allocation must also be known when the key is read. With ten possible values each, the 57 numbers $m_j$ take up to $57\log_210\approx189$ bits, half as many as the key itself. We did not count this cost, and the experiment is meant to test the explanation, not to propose a code.

\begin{table}[t]
\centering
\caption{Error rates (\%) on validation images when the bits are divided equally over the columns ($M=93$), as the theory suggests, or by the same numbers in random order. Measured values are means over 8 tables (24 for the equal division), with standard errors.}
\label{tab:allocate}
\small\setlength{\tabcolsep}{4pt}
\begin{tabular}{llrrrrrr}
\toprule
& & \multicolumn{2}{c}{equal} & \multicolumn{2}{c}{chosen} & \multicolumn{2}{c}{random order}\\
\cmidrule(lr){3-4}\cmidrule(lr){5-6}\cmidrule(lr){7-8}
data & features & predicted & measured & predicted & measured & predicted & measured\\
\midrule
MNIST & PCA & 40.2 & $37.7\pm0.8$ & 28.5 & $26.7\pm0.7$ & 46.4 & $43.9\pm1.6$\\
Fashion-MNIST & PCA & 49.1 & $51.2\pm1.3$ & 34.3 & $34.0\pm1.8$ & 54.7 & $55.3\pm3.1$\\
MNIST & 57 features & 8.2 & $7.1\pm0.1$ & 7.9 & $7.1\pm0.2$ & 9.1 & $8.0\pm0.2$\\
Fashion-MNIST & 57 features & 25.6 & $25.3\pm0.3$ & 24.5 & $23.4\pm0.2$ & 28.4 & $27.6\pm1.3$\\
\bottomrule
\end{tabular}
\end{table}

That PCA suits equal bit budgets poorly is known from nearest-neighbour search. \citet{jegou2010} observed that its first components become a bottleneck when all parts of a code have the same size, and balanced the variances by a rotation. Binary codes led to the same remedy \citep{itq,isohash}. Two points differ here. What must be balanced is not the variance of the features but the importance of the columns, which also contains the teacher: whitening equalises the variances, but on MNIST the ten most important columns still hold 69\% of the total importance, against 71\% before. And the 57 features show that an uneven importance need not do harm when the columns are coupled.

The experiment so far uses the key with the smallest distortion. We asked whether the cost remains when the search is continued from this key on the exact cross-entropy with the same table. We call the result a refined key. Our predictions do not cover refined keys (Section~\ref{sec:limits}). Refinement and unequal bits could repair the same loss, since for the PCA of Fashion-MNIST each of them alone gives about 34\%. We therefore combined them on 24 new tables. All four keys of Table~\ref{tab:both} use the same table: equal bits its first 93 rows, and the chosen allocation the first $2^{m_j}$ rows for column $j$. Two criteria for PCA were fixed before the measurement: unequal bits still help after refinement, and both together are better than either alone, in each case by more than two standard errors of the paired difference. Both were met on both data sets. The gain from unequal bits falls from 12.0 to 8.1 points on MNIST and from 15.9 to 8.4 points on Fashion-MNIST. The two gains thus overlap, by about one third on MNIST and one half on Fashion-MNIST. Refinement in turn still gains $2.6\pm0.3$ and $8.0\pm1.3$ points after the bits have been moved. The fixed number of bits per column therefore remains a cost on the exact loss as well. For the 57 features no gain exceeds 1.1 points.

\begin{table}[t]
\centering\small\setlength{\tabcolsep}{4pt}
\caption{Unequal bits and refinement combined. Validation error (\%), means over 24 new tables with standard errors. All four keys of a row are chosen from the same tables. The last two columns give the gain from unequal bits in points, paired by table.}
\label{tab:both}
\begin{tabular}{@{}llrrrrrr@{}}
\toprule
& & \multicolumn{2}{c}{equal bits} & \multicolumn{2}{c}{chosen bits} & \multicolumn{2}{c}{gain from bits}\\
\cmidrule(lr){3-4}\cmidrule(lr){5-6}\cmidrule(l){7-8}
data & features & smallest $D$ & refined & smallest $D$ & refined & smallest $D$ & refined\\
\midrule
MNIST & PCA & $39.5\pm0.7$ & $33.0\pm0.4$ & $27.5\pm0.4$ & $24.9\pm0.2$ & $12.0\pm0.8$ & $8.1\pm0.4$ \\
Fashion-MNIST & PCA & $50.2\pm1.9$ & $34.7\pm0.5$ & $34.3\pm1.4$ & $26.3\pm0.2$ & $15.9\pm2.4$ & $8.4\pm0.6$ \\
MNIST & 57 features & $7.3\pm0.1$ & $7.2\pm0.1$ & $7.1\pm0.1$ & $7.0\pm0.1$ & $0.2\pm0.1$ & $0.1\pm0.1$ \\
Fashion-MNIST & 57 features & $24.9\pm0.2$ & $24.5\pm0.1$ & $23.9\pm0.1$ & $23.7\pm0.1$ & $1.1\pm0.2$ & $0.8\pm0.2$ \\
\bottomrule

\end{tabular}
\end{table}

\section{Limitations}\label{sec:limits}

\paragraph{Where the bias comes from.} This paragraph concerns the coupled estimate. Part of the low bias is the difference between training and test images. The curve counts errors on images that the teacher was fitted to, and the teacher's own error is lower there than on the test images, by 0.3 to 0.5 points for MNIST and 1.2 to 1.7 points for Fashion-MNIST. Adding this difference to the predictions would move the 18 ratios to 0.85--1.06, with 15 of them still below one.

The rest arises at least partly in the estimated distortion, and mostly for strongly coupled columns. For nearly uncoupled columns the estimated and measured distortions agree closely. For the 57 features the ratio of estimated to measured distortion was 0.70 to 0.96 in ten validation conditions, and lower for larger $M$. Two causes contribute, and we could separate them only in part. Searches 10 to 30 times longer close 14--35\% of the gap. This is a lower limit on the share of the search, since even better keys were found later for some tables. Replica-exchange sampling, which needs no Gaussian approximation, indicates that expectation propagation itself is too low for strongly correlated columns at low temperature. In the one case where the sampling converged down to the lowest temperature, the approximation explains nearly the whole gap. A further possibility, which we have not tested, is that the frozen state is more complex than the zero-entropy rule assumes, as in spin glasses below the stability line of \citet{almeida1978}.

\paragraph{Keys refined on the exact loss.} Our predictions concern the key with the smallest distortion. A key refined on the exact cross-entropy (Section~\ref{sec:allocate}) is again a valid key and can be much better. Table~\ref{tab:refine} shows that the difference is small for the 57 features at $M=93$ and for rotated PCA, but large for PCA and whitened PCA. For Fashion-MNIST the 57 features also change at $M=16$, from 40.7\% to 32.7\%. The predictions overestimate the error of refined keys where refinement helps much. A quadratic approximation need not hold far from the teacher, but the remaining distortion alone does not tell when refinement helps. We have not isolated the cause.

The practical message is that the prediction describes training on the quadratic approximation, and is only an indication of what training on the exact loss would give.

\begin{table}[t]
\centering\small
\caption{Validation error (\%) at $M=93$ of the key with the smallest distortion found, and after refining it on the exact training cross-entropy. $D/D_0$ is the remaining distortion of the first key relative to zero weights. Means over 24 tables.}
\label{tab:refine}
\begin{tabular}{@{}lrrrrrr@{}}
\toprule
& \multicolumn{3}{c}{MNIST} & \multicolumn{3}{c}{Fashion-MNIST}\\
\cmidrule(lr){2-4}\cmidrule(l){5-7}
representation & $D/D_0$ & smallest $D$ & refined & $D/D_0$ & smallest $D$ & refined\\
\midrule
57 features & 0.20 & 7.1 & 7.1 & 0.25 & 25.3 & 24.7 \\
PCA & 0.61 & 37.7 & 32.4 & 0.47 & 51.2 & 34.5 \\
rotated PCA & 0.43 & 19.8 & 19.4 & 0.27 & 22.8 & 22.5 \\
whitened PCA & 0.71 & 50.5 & 45.1 & 0.58 & 58.1 & 47.0 \\
whitened PCA, rotated & 0.63 & 36.8 & 33.0 & 0.49 & 42.9 & 33.7 \\
\bottomrule

\end{tabular}
\end{table}

\paragraph{Shift between training and test data.} The prediction concerns images from the training distribution. KMNIST illustrates this. Its paper describes training and test data as consistent, but a published logistic regression has 81.5\% accuracy on the training images and 67.9\% on the test images \citep{rohlfs2022}, and a user reported that the gap disappears after reshuffling the two parts \citep{kmnistissue}. We therefore excluded the KMNIST test set from the criteria in advance, expecting the prediction to fail there. It did: the teacher's error rises from 18--20\% on validation to 33\% on test images, and the nine ratios of predicted to measured error fall to 0.58--0.88.

\paragraph{Scope.} We studied linear classifiers with 57 fixed features and ten classes on three data sets of $28\times28$ images. The features were not designed here, and their description also costs characters. How to design features for a given description length is a separate question. The idea of using these features with overflowing powers reached us because it did well on the MNIST test images, although our own decisions used no test image. The proof of Proposition~\ref{thm:set} has been checked by a proof assistant (Appendix~\ref{app:proofs}), but no proof has yet been checked by an independent expert. The view of a key as training with restricted weights is broader than our experiments. It would also fit other generators with a limited set of outputs, for example a language model that writes the weights as text, but we have not studied such cases. The curve of Section~\ref{sec:step2} borrows the solution of \eqref{eq:V}, but no theorem controls the error of the predictions.

\section{Related work}

\paragraph{Weights from seeds.} Generating weights from short seeds is not new. MIRACLE \citep{miracle} encodes a random sample of network weights by its index in a shared random sequence, SeedLM \citep{seedlm} stores seeds of pseudo-random generators for blocks of language-model weights, and PRQ \citep{prq} uses pseudo-random implicit codebooks for vector quantisation. They aim at compressing large networks. PRQ selects the nearest codeword for each vector and analyses isotropic Gaussian weights. We study the joint choice over correlated columns and predict classification error.

\paragraph{Quantisation with a Hessian.} GPTQ \citep{gptq} and QuIP \citep{quip,quipsharp} quantise weights under a quadratic loss, and QuIP explains why incoherent bases help. Recent work gives sharp rates in the high-rate regime and explains the role of the basis \citep{li2026,ordentlich2026,watersic}. Optimised product quantisation \citep{opq} chooses a rotation for subspace codebooks. Whether rotating or concentrating the energy is better depends on whether bits can be allocated freely \citep{jokar2026}, and ResQ \citep{resq} gives more bits to a principal subspace of the activations. Our setting has a fixed budget below one bit per weight, where these asymptotics are not meant to apply.

\paragraph{Error rates and rate--distortion.} \citet{gao2019} study rate--distortion bounds for compressing linear models. \citet{resmerita2021} approximate the change of the error rate of a compressed linear classifier for two classes. \citet{ghane2024} give exact asymptotics for one-bit multiclass classifiers on Gaussian mixtures. For language models, the linearity theorem of \citet{higgs} relates small distortions to perplexity. We found no earlier prediction of multiclass error on real data for weights chosen from a few candidates per column.

\paragraph{Selection and coding.} Proposition~\ref{thm:set} is related to maximal inequalities under arbitrary selection \citep{jiao2017}, best-of-$n$ sampling \citep{beirami2024} and mutual covering \citep{liu2019}. Choosing one of $M$ entries per column to approximate a target is also the structure of sparse regression codes \citep{venkataramanan2014}, whose dictionaries are unstructured. In ours the coupling comes from the data. Rigorous results on frozen systems of this type, such as the Ising perceptron \citep{huang2024}, are asymptotic and do not cover a fixed coupling matrix. The closest rigorous model that we know is the nonhierarchical random energy model of \citet{kistler2023}. It has the same limit for every subset, and its limiting free energy is given both under these limits and as a minimum over nested chains with a recursive formula. Our way to compute $V$ has the same structure, which we do not claim as new. Their result is stated for bounded functions, ours for a quadratic loss with a target.

\section{Conclusion}

Choosing a key is ordinary training with an extremely restricted set of weights. A key of 57 characters can still define a useful classifier because its 57 choices are made jointly. The candidates of a single column are poor, but coupled columns correct one another's errors. If a few columns matter much more than the others, the shared scale and the equal number of bits per column cause additional losses, and giving more candidates to the important columns recovers part of the second. The error rate of the key with the smallest distortion can be estimated from training data before any key is searched, to within about 20\% of its value in our single test run. A coarse estimate that treats the columns as uncoupled was more accurate on average, and including the coupling avoided its one large miss. The coupled estimate is still too optimistic, and neither describes keys refined on the exact loss. A proof that controls it, and features designed for this kind of cooperation, are the natural next steps.

\section*{Reproducibility}
Code, formal proofs, frozen keys, predictions, criteria and the raw output of the test run are available at \url{https://github.com/moiku/short-key-classifiers}. The state before the test was fixed in a private working repository, so its date cannot be verified from the public one. The experiments use the KMNIST Dataset (created by CODH), adapted from the Kuzushiji Dataset (created by NIJL and others), \href{https://doi.org/10.20676/00000341}{doi:10.20676/00000341}, licensed under CC BY-SA 4.0.

\section*{Acknowledgment}
The author used Claude (Anthropic) and Codex (OpenAI), generative AI systems, to assist in deriving, checking and formalising the proofs, in writing the experiment and analysis scripts, in searching the literature, and in drafting and editing the English text. The author checked all content and takes full responsibility for it.

\bibliographystyle{plainnat}
\bibliography{refs}

\appendix
\section{The bit budget: proof, computation and limit}\label{app:proofs}

\subsection{Proof of Proposition~\ref{thm:set}}

Logarithms are natural. The proposition has also been formalised and proved in Lean~4 with the Mathlib library, for arbitrary measurable spaces of weights and randomised selection rules. The formal proof uses no axioms beyond the standard ones of Lean. The results in the rest of this appendix have not been formalised.

\begin{proof}
Let $B$ be measurable. If $w_A\in B$, then at least one of the $M^{|A|}$ combinations of candidates in the columns $A$ lies in $B$. By independence of the columns, every fixed combination has law $P_A$. The union bound gives $Q_A(B)\le M^{|A|}P_A(B)$, so $Q_A$ is absolutely continuous with density at most $M^{|A|}$. Averaging the logarithm of the density under $Q_A$ bounds the divergence. Hence $Q$ is feasible in \eqref{eq:V}.
\end{proof}

The candidates within a column need not be independent. The proposition also covers a freely chosen scale, since $\inf_{a>0}\frac12(aw-W_0)\T H(aw-W_0)$ is again a loss that does not depend on the tables.

\subsection{Computing \texorpdfstring{$V$}{V}}\label{app:compute}

The following result reduces the $2^n-1$ limits to one nested chain of column sets and a recursion over the columns. We use it to solve \eqref{eq:V} for 57 columns. The scale is fixed here, because the loss minimised over the scale is not quadratic. The chain comes from the standard uncrossing argument for supermodular functions, and \citet{kistler2023} have the same structure for a related model.

\begin{proposition}[solution of \eqref{eq:V} for Gaussian candidates]\label{thm:chain}
Let $P_j=N(0,\tau_j^2I_k)$ with $\tau_j>0$, $\ell(w)=\frac12(w-c)\T H(w-c)$ with a target $c\in\R^{nk}$ and $H\succeq0$, and $M>1$. Then
\begin{enumerate}
\item $V$ is attained by a non-degenerate Gaussian law;
\item there are optimal multipliers whose positive entries belong to one nested chain $A_1\subset A_2\subset\cdots$ of sets with active constraints;
\item $V=\max\{G(T)-\log M\sum_jT_j\}$, with the maximum over orders of the columns and $T_1\ge\dots\ge T_n\ge0$. Here $G(T)=G_0$ is obtained from $G_n=\ell$ by $G_{j-1}(w_{<j})=-T_j\log\E_{w_j\sim P_j}\exp(-G_j/T_j)$, read as the minimum over $w_j$ if $T_j=0$.
\end{enumerate}
\end{proposition}

\begin{proof}
\emph{Gaussian laws suffice.} If $\KL(Q\|P)<\infty$, we compare $Q$ with the law obtained by tilting $P$ with $\exp(\alpha\min(\|w\|^2,t))$, where $0<\alpha<1/(2\max_j\tau_j^2)$. Letting $t\to\infty$ shows that $\E_Q\|w\|^2<\infty$. By absolute continuity the covariance is positive definite. Let $\Gamma$ be the Gaussian law with the same mean and covariance. Since $\log(d\Gamma_A/dP_A)$ is quadratic,
\[
\KL(Q_A\|P_A)=\KL(Q_A\|\Gamma_A)+\KL(\Gamma_A\|P_A).
\]
Replacing $Q$ by $\Gamma$ keeps the loss and relaxes the constraints.

\emph{Attainment.} The divergence of a Gaussian law with mean $\bar w$ from $P$ is $\frac12(\sum_j\|\bar w_j\|^2/\tau_j^2+\sum_i(\lambda_i-1-\log\lambda_i))$, where $\lambda_i$ are the eigenvalues of the covariance after dividing the coordinates of every column $j$ by $\tau_j$. The constraint for the set of all columns bounds $\bar w$ and keeps every $\lambda_i$ away from $0$ and $\infty$. The feasible set is compact and the loss is continuous.

\emph{Duality.} From here on $Q$ is Gaussian and non-degenerate, so all divergences are finite. In the mean and the covariance, the divergences are convex and the loss is linear up to a convex quadratic in the mean. The prior satisfies all constraints strictly because $M>1$. Hence optimal multipliers $\mu_A\ge0$ exist.

\emph{Chain.} Put $\Delta_A=\KL(Q_A\|P_A)-|A|\log M$ and $\Delta_\emptyset=0$. Since $P$ is a product,
\[
\Delta_{A\cup B}+\Delta_{A\cap B}-\Delta_A-\Delta_B=I_Q(w_{A\setminus B};w_{B\setminus A}\mid w_{A\cap B})\ge0.
\]
Among the optimal multipliers with a fixed sum, where the empty set may carry weight, take one that maximises $\sum_A\mu_A|A|^2$. It exists because these multipliers form a compact set. Suppose that $\mu_A,\mu_B>0$ and neither set contains the other. Moving $\delta=\min(\mu_A,\mu_B)$ from $A$ and $B$ to $A\cap B$ and $A\cup B$ does not decrease the Lagrangian for any $Q$, so the multipliers remain optimal. But $\sum_A\mu_A|A|^2$ grows by $2\delta|A\setminus B||B\setminus A|>0$, a contradiction. Complementary slackness shows that the constraints of the chain are active.

\emph{Elimination.} Extend the chain to a full order of the columns, let $\mu_i$ be the multiplier of the set of the first $i$ columns, and set $T_j=\sum_{i\ge j}\mu_i$. By the chain rule for the divergence the Lagrangian is
\[
\E_Q\ell+\sum_jT_j\,\E_Q\KL(Q_{w_j\mid w_{<j}}\|P_j)-\log M\sum_jT_j .
\]
Eliminate the columns from the last to the first with
\[
\inf_\nu\{\E_\nu q+T\,\KL(\nu\|P_j)\}=-T\log\E_{P_j}e^{-q/T}.
\]
Every step keeps a convex quadratic function and a Gaussian conditional law. For $T_j=0$ take a minimiser that is affine in $w_{<j}$, add a small Gaussian noise and let it vanish. This gives the value $V$ for the optimal chain. Conversely, every order and every $T_1\ge\dots\ge T_n\ge0$ correspond to the multipliers $\mu_i=T_i-T_{i+1}\ge0$ with $T_{n+1}=0$, so by weak duality no choice exceeds $V$.
\end{proof}

\subsection{A limit in which the bound is attained}\label{app:limit}

This result shows that the form of \eqref{eq:V} is right when every column has many weights. The argument is close to the multivariate covering lemma \citep{noorzad2015} and to \citet{kistler2023}. The Hessian of logistic regression does not satisfy the assumption on $H$ in general, and $k=9$ is far from the limit, so we do not use the result for predictions.

\begin{proposition}[attainment for large $k$]\label{thm:limit}
Fix $n$ and let $k\to\infty$ with $M_k=\lfloor2^{kR}\rfloor$, $R\ge0$. Let $H=\Lambda\otimes I_k/k$ with $\Lambda\succ0$, let all candidates be independent with law $N(0,I_k)$, and let $\ell(w)=\frac12(w-c)\T H(w-c)$ with a target $c$ that satisfies $cc\T/k\to\Psi$ when it is written as an $n\times k$ matrix. Let $V_k$ be the value \eqref{eq:V} for this problem. Then $\lim\E\min_x\ell=\lim V_k=v(\Psi,R\log2)$, where
\[
v(\Psi,r)=\min\Bigl\{\tfrac12\tr\Lambda\bigl(\Sigma+(U-\Psi^{1/2})(U-\Psi^{1/2})\T\bigr)\;:\;\kappa_A(U,\Sigma)\le|A|r\text{ for all }A\Bigr\},
\]
$\kappa_A(U,\Sigma)=\frac12(\|U_A\|_F^2+\tr \Sigma_A-\log\det \Sigma_A-|A|)$, over $U\in\R^{n\times n}$ and positive definite $\Sigma\in\R^{n\times n}$. Here $U_A$ contains the rows of $U$ in $A$, and $\Sigma_A$ is the corresponding principal submatrix.
\end{proposition}

\begin{proof}
\emph{Value of $V_k$.} By Proposition~\ref{thm:chain} we may restrict to Gaussian laws (for $M_k=1$ only $Q=P$ is feasible). Averaging the covariance over simultaneous sign changes and permutations of the $k$ coordinates gives the form $\Sigma\otimes I_k$, keeps the loss and, by convexity, the constraints. The mean is kept, since the loss and the divergences split into a part for the mean and a part for the covariance. For $k\ge n$ rotate the target to $\sqrt k\,[\Psi_k^{1/2},0]$ with $\Psi_k=cc\T/k$. Setting the remaining coordinates of the mean to zero increases neither the loss nor the divergences. Hence $V_k=v(\Psi_k,(\log M_k)/k)$. Compactness, together with mixing any feasible point with the strictly feasible point $(0,I)$, gives $V_k\to v(\Psi,R\log2)$.

\emph{Lower bound.} This is Proposition~\ref{thm:set}.

\emph{Attainment for $R>0$.} Let $r=R\log2$, take $(U,\Sigma)$ with $\kappa_A(U,\Sigma)<|A|r$ for all non-empty $A$, let $Q$ be the corresponding Gaussian law and let $L$ be the limit of its loss. Write $\rho=dQ/dP$ and $\rho_A=dQ_A/dP_A$. For $\epsilon>0$ let $\mathcal G$ be the event that $\ell\le L+\epsilon$ and $\log\rho_A\le k(\kappa_A+\epsilon)$ for all $A$. The variances of the Gaussian quadratic forms and Chebyshev's inequality give $Q(\mathcal G)\to1$. Consider
\[
Y=M^{-n}\sum_x\rho(w(x))\mathbf 1_{\mathcal G}(w(x)),\qquad \E Y=Q(\mathcal G).
\]
The fraction of pairs of keys that agree exactly on the columns $A$ is at most $M^{-|A|}$. Let $g_A(w_A)$ be the integral of $\rho\mathbf 1_{\mathcal G}$ over the columns outside $A$. It is at most $\rho_A$, and it vanishes unless $\log\rho_A\le k(\kappa_A+\epsilon)$. Hence $0\le g_A\le e^{k(\kappa_A+\epsilon)}$ and $\E g_A\le1$. Given $w_A$, the other columns of the two keys are independent, so such a pair contributes $\E g_A^2$, which is at most $e^{k(\kappa_A+\epsilon)}$. Pairs that share no column are independent. Therefore
\[
\operatorname{Var}Y\le\sum_{A\ne\emptyset}M^{-|A|}e^{k(\kappa_A+\epsilon)}\to0
\]
for small $\epsilon$, since $M_k\ge2^{kR}/2$. With probability tending to one $Y>0$, and then some key has $\ell\le L+\epsilon$. On the complement use one fixed key, whose loss has a bounded second moment, and the Cauchy--Schwarz inequality. Mixing with $(0,I)$ gives strictly feasible points whose loss approaches $v(\Psi,r)$. For $R=0$ we have $M_k=1$, and the claim is a direct computation.
\end{proof}

\section{Details of the experiments}\label{app:details}

\paragraph{Predictions.} The curves of Section~\ref{sec:step2} use $b\in\{2.1,2.8,3.6,4.5,5.4,6.5\}$, extended to 7.2 or 7.8 where needed, with linear interpolation of the error in $\log D$. In one condition (rotated PCA of Fashion-MNIST at $M=256$) the estimated $D/D_0=0.188$ fell slightly below the end of the curve at 0.194, and we used the error rate at the end point, 19.45\%. A linear continuation would give 19.28\%. For $M=16,24,32,93,256$ the uncoupled estimate uses $b(M)=2.29,\,2.79,\,3.15,\,4.55,\,5.91$. The predictions were computed during development and were not changed for the test.

\paragraph{Effective number of bits.} The number $b(M)$ comes from the problem with $H$ proportional to the identity, in which every column simply takes its nearest candidate. Let the target $w\in\R^{n\times k}$ have a uniformly random direction and $\|w\|_F^2=nk$, and let the candidates be $az_1,\dots,az_M$ with $z_m\sim N(0,I_k)$ and a common scale $a$. The relative distortion with the best scale is
\[
s(M)=\min_{a>0}\frac1k\,\E\min_{m\le M}\|w_j-az_m\|^2=\min_{a>0}\frac1k\,\E\int_0^\infty\bigl(1-F_{k,\|w_j\|^2/a^2}(t/a^2)\bigr)^M\,dt,
\]
where $F_{k,\lambda}$ is the distribution function of the noncentral chi-squared law with $k$ degrees of freedom and noncentrality $\lambda$. We compute the integral numerically and average over 40 random targets with $n=57$. A Gaussian source in $k$ dimensions with unit variance reaches the relative distortion $2^{-2b/k}$ at a rate of $b$ bits, so we set $b(M)=-\frac k2\log_2s(M)$. Replacing $n=57$ by 10 or 500 changes $b(M)$ by less than 0.02 for $M=16$, 93 and 256.

\paragraph{Expectation propagation.} Write $Z(\beta)$ as a sum over $x$ of the Gaussian factor $e^{-\beta D}$. The influence of the candidate set of column $j$ is replaced by a Gaussian factor $\exp(-\frac12w_j\T L_jw_j+h_j\T w_j)$. All factors together with $e^{-\beta D}$ define a Gaussian law, with mean $\bar w_j$ and precision $\Pi_j$ for column $j$ alone. Removing the factor of column $j$ leaves the precision $\Pi_j-L_j$ and the linear term $\Pi_j\bar w_j-h_j$. With these, the mean and covariance over the $M$ actual candidates are computed exactly, and new $L_j$ and $h_j$ are chosen so that the Gaussian law has the same mean and covariance. All columns are updated in parallel, with step size 0.5 for at most 80 iterations, then 0.2 for 160 and 0.07 for 400, each time from the last converged temperature. At the highest temperature the factors start from the mean and covariance of all candidates. The iteration counts as converged when the root mean square difference between the two means is below $10^{-3}$ of the size of the candidates. We use 22 values of $\beta D_0$ in geometric progression from 60 to 30{,}000 and stop earlier when the entropy per column falls below $-0.02$ bits or no step size converges. If the entropy per column is then still above 0.02 bits, a line in $\log\beta$ is fitted to its last three values and continued to zero, and the integral of $S/\beta^2$ over this part is added to $F$. The scale is varied in steps of 0.4 in $\log a$ until the minimum is bracketed, and a parabola through three points gives the minimum.

\paragraph{Extrapolation.} We repeated the 18 predictions of the test with other rules, on the same tables and after the test. Fitting the line to the last two or five values instead of three changes a prediction by at most 0.7 points. An exponential decay of the entropy in $\log\beta$ instead of a line changes it by at most 2.2 points (PCA of MNIST at $M=256$). All 18 ratios stay in $[0.8,1.25]$ under each of these rules. The extrapolation itself cannot be left out for PCA and for the 57 features of Fashion-MNIST: without it the estimate is far too low, and for the PCA of Fashion-MNIST at $M=93$ and 256 it is even negative.

\paragraph{Computing time.} At this size the prediction does not save time. For the 57 features and the PCA of MNIST, in one process on an Apple M4 Max, the curve takes 100 and 128 seconds and serves all $M$. The coupled estimate at $M=93$ adds 13 and 8 seconds for each of three tables. The key search takes 4 and 6 seconds for a table, so about 100 and 130 seconds for 24 tables. What the prediction offers is an answer that does not depend on the quality of a search, and a calculation in which single ingredients can be changed (Section~\ref{sec:why}).

\paragraph{Tables.} The tables used for the predictions, for development and for the test come from disjoint sets of random seeds. An overflow table consists of 93 consecutive integers with a random starting point between 200 and $10^6$.

\paragraph{Secondary test criteria.} (i) Separate choice raises the error of the 57 features by at least 22 points and that of PCA by less than 10 points on both data sets. (ii) Tuned column scales lower the error of whitened PCA by at least 6 points on both. (iii) The ratio for overflow tables lies in $[0.8,1.25]$ on both. All three were met.

\paragraph{Unequal bits (Section~\ref{sec:allocate}).} Column $j$ uses the first $2^{m_j}$ rows of a shared table of uniform random entries. The uncoupled estimate gives it $b(2^{m_j})$ bits. The criteria, for both data sets, were: (i) the chosen allocation lowers the error of PCA by at least 5 points; (ii) the random order raises it; (iii) for the 57 features the gain is at most a quarter of that for PCA; (iv) all eight ratios lie in $[0.8,1.25]$. For (ii) on Fashion-MNIST the increase of 4.1 points is not clear against its standard error of 3.3. We did not use the coupled estimate, because its iteration does not converge when some columns have only a few candidates. This was decided after computing it for one condition and before any measurement. The criteria for Table~\ref{tab:both} were fixed after we had seen the training loss, but no error rate, of the four keys on one further table that is not used.

\end{document}